\documentclass[runningheads,envcountsame]{llncs}
\usepackage[T1]{fontenc}

\usepackage{graphicx}

\usepackage{mathdots}
\usepackage[ruled,vlined]{algorithm2e}\SetArgSty{upshape}
\usepackage{float}

\usepackage{amsxtra, amsfonts, amssymb, amstext, amsmath, mathtools}%
\usepackage{enumitem}
\usepackage{booktabs}
\usepackage{nicefrac}
\usepackage{xspace}
\usepackage{url}
\usepackage{subcaption} 

\usepackage[dvipsnames]{xcolor} 

\usepackage{hyperref}
\usepackage{cleveref} 

\crefname{theorem}{Theorem}{Theorems}
\crefname{lemma}{Lemma}{Lemmas}
\crefname{corollary}{Corollary}{Corollaries}
\crefname{definition}{Definition}{Definitions}

\usepackage{etoolbox}
\AtEndEnvironment{proof}{\hfill\qed}

\newcommand{\NSGA}{\mbox{NSGA}\nobreakdash-II\xspace}

\newcommand{\onemax}{\textsc{OneMax}\xspace}
\newcommand{\LO}{\textsc{Leading\-Ones}\xspace}
\newcommand{\leadingones}{\LO}

\newcommand{\jump}{\textsc{Jump}\xspace}
\newcommand{\oneminmax}{\textsc{OneMinMax}\xspace}
\newcommand{\cocz}{\textsc{COCZ}\xspace}

\newcommand{\lotz}{\textsc{\normalfont LOTZ}\xspace}
\newcommand{\ojzj}{\textsc{OneJumpZeroJump}\xspace}
\newcommand{\fd}{\ensuremath{_{\text{\normalfont FD}}}}

\newcommand{\omm}{\textsc{\normalfont OMM}\xspace}
\newcommand{\ojzjk}{\textsc{{\normalfont OJZJ}\ensuremath{_k}}\xspace}
\newcommand{\ojzjkfd}{\textsc{{\normalfont OJZJ}\ensuremath{_k}\fd}\xspace}
\newcommand{\ommfd}{\omm{}\fd\xspace}

\newcommand{\lotzfd}{\lotz{}\fd\xspace}

\newcommand{\gsemo}{\textsc{GSEMO}\xspace}
\newcommand{\gsemon}{\textsc{GSEMO}$_0$\xspace}

\newcommand{\preceqF}{\ensuremath{\preceq_{F}}}

\newcommand{\R}{\ensuremath{\mathbb{R}}}

\newcommand{\N}{\ensuremath{\mathbb{N}}} 
\newcommand{\Z}{\ensuremath{\mathbb{Z}}}

\newcommand{\calA}{\ensuremath{\mathcal{A}}}

\let\originalleft\left
\let\originalright\right
\renewcommand{\left}{\mathopen{}\mathclose\bgroup\originalleft}
\renewcommand{\right}{\aftergroup\egroup\originalright}

\DeclarePairedDelimiterXPP{\ones}[1]{}{\lvert}{\rvert}{_1}{#1}
\DeclarePairedDelimiterXPP{\zeros}[1]{}{\lvert}{\rvert}{_0}{#1}

\begin{document}
{\sloppy

\title{Full-Dimensional Many-Objective Benchmarks for Discrete Multi-Objective Optimization}
\titlerunning{Full-Dimensional Discrete Many-Objective Benchmarks} 


\author{Benjamin Doerr\inst{1} \and Martin~S. Krejca\inst{1}\and Dieks Scholten\inst{2}}

\authorrunning{B.~Doerr et al.}
%
\institute{Laboratoire d'Informatique (LIX), CNRS, École Polytechnique,\\
    Institut Polytechnique de Paris, Palaiseau, France
    \email{firstname.lastname@polytechnique.edu}\\
    \and École Polytechnique, Institut Polytechnique de Paris, Palaiseau, France\\
    \email{dieks.scholten@polytechnique.edu}}

\maketitle

\begin{abstract}
    The mathematical runtime analysis of multi-objective evolutionary algorithms has made huge progress in the last years. Yet, most results regard bi-objective problems only. The few existing many-objective benchmarks are mostly obtained by defining classic bi-objective benchmarks on disjoint sets of decision variables. This leads to specific structural properties, among others, that only even numbers $m$ of objectives can occur, and that the Pareto front of such problems is an only $m/2$ dimensional object, whereas in most practical problems, $m$-objective problems lead to $m-1$ dimensional Pareto fronts.

    In this work, we propose an alternative way to construct many-objective benchmarks from bi-objective ones. It overcomes the mentioned weaknesses of the previous construction. At the same time, the new benchmarks are natural extensions of the bi-objective benchmarks and they are comparable to the previous construction in many respects, including that they have the same Pareto fronts. This allows to prove comparable runtime guarantees, as we show for the OneMinMax, LeadingOnesTrailingZeros (LOTZ) and OneJumpZeroJump benchmarks. The new construction also overcomes the problem that the size of the largest incomparable set in the LOTZ benchmark in the classic construction is drastically larger than the Pareto front. This allows to prove the first near-tight runtime guarantees for a many-objective LOTZ benchmark. 
\end{abstract}


\section{Introduction}
\label{sec:introduction}
Many complex real-world problems involve multiple conflicting objectives. For such \emph{multi-objective optimization problems}, evolutionary algorithms are among the most popular and successful approaches in practice~\cite{ZhouQLZSZ11}.

For around thirty years, \emph{multi-objective evolutionary algorithms} (MOEAs) have also been studied also via theoretical means, in particular, under the runtime analysis paradigm~\cite{LaumannsTZ04}. These works typically study how MOEAs cope with simple, well-understood benchmark problems, and from this derive insights into their strengths and weaknesses and their general working principles.

While the vast majority of the runtime analyses of MOEAs are limited to bi-objective problems, relatively tight bounds exist for the runtime of the main MOEAs (G)SEMO, SMS-EMOA, SPEA2, and NSGA-II/III on many-objective versions of the classic bi-objective benchmarks~\cite{LaumannsTZ04,WiethegerD24}. A limitation of the existing analysis of many-objective benchmarks, as we argue in this work, lies in the construction of the benchmarks themselves.

The standard framework for extending bi-objective problems to many-objective problems copies the same bi-objective problem $m'$ times, giving a problem with $2m'$ objectives. We call this framework the \emph{repetitive multi-objective} framework. This construction typically gives a problem having $2m'$ objectives, but a Pareto front that is the cross-product of $m'$ bi-objective fronts, hence essentially an $m'$-dimensional object. This is a crucial difference to typical real-world problems, where the dimension of the Pareto front is one less than the number of objectives. Another limitation is that this construction can only give benchmarks having an even number of objectives.

To overcome these limitations, we propose a novel construction of many-objective benchmarks from bi-objective ones. Again defined on $m'$ blocks, it only uses the first objective of the original problem on these blocks, and as $(m'+1)$-st objective the sum of the second objectives on the blocks. We call this framework the \emph{full-dimensional multi-objective} framework as it typically defines $(m'+1)$-objective problems having a Pareto front that is an $m'$-dimensional object.

As we will show, this framework results in the same Pareto fronts as the repetitive one. This allows for an easy comparison of results for the two types of benchmarks. It also allows to transfer some results from the repetitive benchmark to the new one, as we will show for the runtime of the (G)SEMO on the many-objective \oneminmax, \lotz, and \ojzj problems. We argue briefly that comparable transfers are possible for the NSGA-II/III, SMS-EMOA, and SPEA2.

A positive side-effect of our construction is that it admits fewer incomparable solutions below the Pareto front. This avoids a problem the previous construction displayed for the $m$-objective \lotz problem. There the Pareto front had cardinality $(n'+1)^{m'}$, but (relatively far from the Pareto front), incomparable sets of size $\Theta((n'+1)^{2m'-1})$ exist~\cite{OprisDNS24}. While it might be interesting to study such problems in future work, it had the negative consequence that the known upper and lower bounds for the runtime of this LOTZ benchmark were far apart.

For these reasons, we feel that our alternative construction of many-objective benchmarks is more natural than the previous one, and therefore should possibly be preferred in future works.


\section{Related Work}
While most of the research on MOEAs is empirical, theoretical research has always supported the understanding and design of these algorithms. The mathematical runtime analysis \cite{NeumannW10,AugerD11,Jansen13,ZhouYQ19,DoerrN20} has started with simple algorithms such as the \emph{Simple Evolutionary Multi-objective Optimizer} (SEMO)~\cite{LaumannsTZ04} and the \emph{Global SEMO} (\gsemo)~\cite{Giel03} more than twenty years ago. It has moved on to more practically relevant algorithms later, including the MOEA/D~\cite{LiZZZ16}, \NSGA/III~\cite{ZhengD23aij,WiethegerD23}, SPEA2~\cite{RenBLQ24}, SMS-EMOA~\cite{BianZLQ23}, and PAES~\cite{Opris25foga}.

Different from empirical research, most theoretical work is focused on bi-objective problems. We refer to~\cite{WiethegerD24} for a discussion of early runtime guarantees on MOEAs for many-objective problems such as~\cite{LaumannsTZ04,BianQT18ijcaigeneral,ZhengD24} and remark here only that these bounds are far from optimal in most cases. This was overcome  in~\cite{WiethegerD24}, where an in-depth study of the runtimes of all major MOEAs (apart from decomposition-based ones) on the \omm, \cocz, \lotz, and \ojzjk benchmarks was conducted (we note that in parallel and independent work, similar results were obtained for the NSGA-III~\cite{OprisDNS24} and the SPEA2~\cite{RenBLQ24}). All these works regard many-objective benchmarks following the repetitive construction of~\cite{LaumannsTZ04}.

Another major theoretical result on many-objective optimization is \cite{ZhengD24many}, which proves that the NSGA-II cannot efficiently optimize the \omm benchmark when the number of objectives is three or more (and even). Here again for even numbers of objectives the repetitive construction was used. For three objectives, an ad-hoc construction of an \omm-type benchmark was given. As we shall see later, it agrees with our full-dimensional construction (in the limited case of three objectives).


\section{Preliminaries}
In this section, we briefly set the notation and language for multi-objective optimization, and define the benchmarks and algorithms we regard.

In terms of general notation, we write $\N = \{1,2,3,\dots\}$ and $[n] = [1..n] = \{1,2,\dots, \lfloor n \rfloor\}$ for all $n \in \R$.

\subsection{Multi-Objective Optimization}

A multi-objective optimization problem consists of a search space $\Omega$ together with an $m$-objective function $f = (f_1, f_2, \dots, f_m)$, where each objective $f_i : \Omega \to \R$ and $m \in \N$ with $m \ge 2$.
In this text, we assume we want to maximize every objective. We also assume that the objective functions are pseudo-Boolean functions, that is, the search space is $\Omega = \{0,1\}^n$ for some $n \in \N$, which is called the \emph{problem size}.

Since the objectives may conflict, a multi-objective problem may not have solutions that are best in every objective. We therefore work with the notion of \emph{Pareto optimality}. Let $s, r \in \R^m$. We say that $s$ \emph{dominates} $r$, written $s \succeq r$, if $s_i \geq r_i$ for all $i \in [m]$. We say that $s$ \emph{strictly dominates} $r$, written $s \succ r$, if in addition there exists a $j \in [m]$ with $s_j > r_j$. We extend this notation to the search space in the natural way, that is, we write $x \succ_f y$ or simply $x \succ y$ when $f(x) \succ f(y)$. A solution $x$ is \emph{Pareto optimal} (w.r.t.~$f$) if no solution $y \in \{0,1\}^n$ satisfies $f(x) \prec f(y)$, i.e., no objective value strictly dominates $f(x)$. The Pareto set of $f$ then is the set of all  Pareto optimal solutions, the Pareto front is its image under $f$, that is, the set of all Pareto optimal solution values. We write $M(f)$ for the size of the Pareto front.

When for two solutions $x$ and $y$ neither dominates the other, we call them \emph{incomparable}. We call a set $P$ of solutions incomparable if any two of them are incomparable. We denote the size of a largest incomparable set of solutions by $S(f)$. We note that $M(f) \leq S(f)$.

Since multi-objective problems generally do not have a single optimal solution, the usual solution concept is to compute a set of solutions that witnesses (or covers) the Pareto front, and then let a human decision maker decide which solution to adopt.


\subsection{Benchmarks}
We consider the following, three most-common benchmarks in the runtime analysis of multi-objective evolutionary algorithms.

The \oneminmax (\omm) benchmark, first proposed in~\cite{GielL10}, is a bi-objective version of the famous \onemax benchmark. For $x \in \{0,1\}^n$, we have $\omm(x) := (|x|_1, |x|_0)$, where $|x|_1$ counts the number of 1-bits and $|x|_0$ counts the number of 0-bits.\footnote{We note that the order of the objectives here is swapped compared to \cite{GielL10}, but we feel that our notation, which is taken from \cite{WiethegerD24arxiv}, makes more sense.} Since we have $\omm(x) = (|x|_1, n-|x|_1)$, no two solutions strictly dominate each other, and hence all are Pareto optimal. Note that since there are $2^n$ such solutions, computing the Pareto front is still not trivial.

The \textsc{LeadingOnesTrailingZeros} (\lotz) benchmark, proposed first in~\cite{LaumannsTZ04}, is a bi-objective version of the \leadingones benchmark proposed in~\cite{Rudolph97}. Its two objectives count the number of consecutive ones at the start of the bitstring and the number of consecutive zeros at the end of the bitstring. Hence for all $x \in \{0,1\}^n$, we have $\lotz(x) = (\text{LO}(x), \text{TZ}(x)) = (\sum_{i=1}^{n} \prod_{j=1}^i x_j, \sum_{i=1}^n \prod_{j=i}^n (1-x_j))$.

The \textsc{OneJumpZeroJump} (\ojzjk) benchmark, first proposed in~\cite{DoerrZ21aaai}, is a bi-objective version of the \jump benchmark proposed in~\cite{DrosteJW02}. For a difficulty parameter $k \in [2..n/2]$, for all
$x \in \{0,1\}^n$ we have $\ojzjk(x) = (\text{OJ}_k(x), \text{ZJ}_k(x))$ with $\text{OJ}_k(x) = \text{Jump}_k(|x|_1)$ and $\text{ZJ}_k(x) = \jump_k(|x|_0)$, where
$\jump_k(a) = a + k$ if $a \le n-k$ or $a = n$, and $\jump_k(a) = n - a$ otherwise.
For all these benchmarks, many-objective versions have been proposed. We discuss them in Section~\ref{sec:framework-and-properties}.


\subsection{Multi-Objective Evolutionary Algorithms}
For reasons of space and clarity of exposition, we shall conduct most of our proofs in detail for the  (G)SEMO algorithm. Therefore, we only detail this algorithm now and refer to the original works \cite{BeumeNE07,ZitzlerBT07,DebPAM02,DebJ14,ZitzlerLT01} for the SMS-EMOA, $(\mu+1)$-SIBEA, NSGA-II, NSGA-III, and SPEA2, or alternatively to the runtime analysis work~\cite{WiethegerD24arxiv}, which uses exactly the same notation as us.

The \emph{Global Simple Evolutionary Multi-objective Optimizer} (\gsemo) is one of the simplest MOEAs, and therefore the most prominent one in theoretical analyses.
The \gsemo starts with a population consisting of a single random solution. In each iteration, a parent solution is sampled uniformly at random from the population. Its child is generated by independently flipping each bit with probability $1/n$. The resulting offspring is added to the population if it is not strictly dominated by another member of the population. If it is added, any solution dominated by it is removed. Consequently, the population of the \gsemo always is an incomparable set.
The algorithm is detailed in pseudo-code in the Appendix. If the bit-wise mutation is replaced by one-bit mutation, the algorithm is called SEMO.

When talking about the \emph{runtime} of an algorithm, we refer to the number of function (or ``fitness'') evaluations performed until the population of the algorithm witnesses the Pareto front.


\section{Construction of Full-Dimensional Many-Objective Benchmarks and Basic Properties}\label{sec:framework-and-properties}

In this section, we propose our construction of many-objective benchmarks from bi-objective ones. Like the classic repetitive construction from~\cite{LaumannsTZ04}, it builds on a partition of the bit string into blocks. To this aim, we use the following notation throughout this section.

Let $n, m' \in \N$ such that $m'$ divides $n$. We call $m'$ the \emph{number of blocks} and $n' := n / m'$ the \emph{block length}. For $x \in \{0,1\}^n$ and $i \in [1..m']$,  we write $x^i := x_{n' (i-1)+1}x_{n' (i-1) + 2}\dots x_{n' i}$, the $i$-th block of~$x$.

The repetitive many-objective benchmark construction of \cite{LaumannsTZ04} lifts a bi-objective benchmark to one with $m = 2m'$ objectives as follows.
\begin{definition}
    \label{def:repetitive-multi-objective-benchmark}
    Let~$B = (f,g) : \{0,1\}^{n'} \to \R^2$ be a bi-objective problem. Let~$m = 2m'$.
    Then the \textbf{$m$-objective repetitive version of $B$}, denoted by~$mB$, is the problem $mB = (f^1, g^1, \dots, f^{m'}, g^{m'})$ defined by $(f^1(x), g^1(x), \dots, f^{m'}(x), g^{m'}(x))$ $ : =  (f(x^1), g(x^1), \dots, f(x^{m'}), g(x^{m'}))$ for all $x \in \{0,1\}^n$.
\end{definition}

This construction has first been used in \cite{LaumannsTZ04} to define a many-objective extension of the \textsc{LeadingOnesTrailingZeros} benchmark. It was subsequently used in \cite{ZhengD24many} for the \oneminmax benchmark, and in \cite{ZhengD24} for the \ojzj benchmark. We note that the many-objective version of the \textsc{CountingOnesCountingZeros} (\cocz) benchmark given in~\cite{LaumannsTZ04} does not follow this construction; this is the reason why we do not discuss any many-objective versions of \cocz in this work.

We immediately see that some solution $y$ dominates $x$ in $mB$ if and only if $y^i$ dominates $x^i$ in $B$ for all $i \in [m']$.
Since we are later comparing the Pareto fronts of the repetitive and our construction, let us quickly characterize the Pareto fronts of the repetitive construction. The following result is elementary, and has several times been used for particular bi-objective benchmarks, but we are not aware of a published proof of the general statement.

\begin{lemma}\label{lem:repetitivePF}
    Let $B = (f,g)  : \{0,1\}^{n'} \to \R^2$ be a bi-objective problem and let $m = 2m'$. Let $R = mB$ be the repetitive version of $B$ on $m'$ blocks. Then  $x \in \{0,1\}^n$ is Pareto optimal w.r.t. $R$ if and only if, for all blocks $i \in [m']$,  $x^i$ is Pareto optimal w.r.t. $B$.
\end{lemma}

The repetitive construction has a few undesirable properties. The obvious one is that it can only define $m$-objective problems for even numbers~$m$. This is not a problem for theoretical works studying an asymptotic behavior for growing value of $m$. In practice, however, $m$ is small and considerable differences between $2$, $3$, and more objectives are observed. For that reason, missing all small odd values for $m$ is undesirable.

A bigger problem is the particular, uncommon shape of the Pareto front. As visible from Lemma~\ref{lem:repetitivePF}, the Pareto front of the $m$-objective problem is the Cartesian product of the bi-objective Pareto fronts. Since a bi-objective Pareto front is essentially a one-dimensional object, this implies that the Pareto front of the $m$-objective problems is essentially $m/2$-dimensional, different from the $m-1$ dimensions observed often in practice. We will not define here a notion of dimension for discrete objects. A reader unhappy with this informal treatment is invited to regard the \oneminmax benchmark as example. The Pareto front of the bi-objective problem is a subset of the one-dimensional affine space $\{(a,b) \in \R^2 \mid a+b = n'\}$. Consequently, the Pareto front of the $m$-objective \oneminmax benchmark is a subset of the $m'$-fold product of this affine space, which is an affine space of dimension $m' = m/2$.

The main contribution of this work is the definition and later analysis of the following many-objective benchmark construction, which will overcome these and other problems. At the same time, our new construction inherits several properties of the previous construction, which means that results for the two constructions are comparable to some extent, and also similar proofs methods can be applied.

\begin{definition}        \label{def:global-multi-objective-benchmark}
    Let~$B = (f,g) : \{0,1\}^{n'} \to \R^2$ be a bi-objective problem. Let~$m = m'+1$.
    Then the \textbf{$m$-objective full-dimensional version of $B$}, denoted by $mB\fd$, is the problem $mB\fd = (f^1, f^2, \dots, f^{m'}, G)$ defined by \\$(f^1(x), f^2(x), \dots, f^{m'}(x), G(x)) $ $: =  (f(x^1), f(x^2), \dots, f(x^{m'}), \sum_{i=1}^{m'}g(x^i))$ for all $x \in \{0,1\}^n$.
\end{definition}

We start with the following elementary observation that domination relations in the repetitive benchmark extend to the full-dimensional one.

\begin{lemma}
    \label{lem:general-domination-relation-between-GMO-RMO}
    Let~$B=(f,g)$ denote a bi-objective problem. Let $R = (2m')B$ and $F = (m'+1)B\fd$ be the repetitive and full-dimensional versions of $B$ on $m'$ blocks. Then for any two solutions~$x$ and~$y$, we have
    \begin{gather}
        x \preceq_R y \implies x \preceq_F y; \label{eq:dom1}\\
        x \prec_R y \implies x \prec_F y; \label{eq:dom2}\\
        x \preceq_F y \implies x \not\succ_R y. \tag{$2'$} \label{eq:dom2prime}
    \end{gather}
\end{lemma}
\begin{proof}
    \Cref{eq:dom1} follows directly from the definition: The first $m'$ objectives of $F$ are also objectives of $R$ and the final objective of $F$ is a sum of objectives of $R$. Hence the dominance w.r.t.\ $R$ extends to the dominance w.r.t.~$F$.

    For \Cref{eq:dom2} we only have to show that there exists a block $i$ such that either $f(x^i) < f(y^i)$ or $g(x^i) < g(y^i)$. The other requirements follow from \Cref{eq:dom1}, since $x \prec_R y$ implies $x \preceq_R y$. Namely, if $f(x^i) < f(y^i)$ holds for some block $i$ that statement is trivially true. If $g(x^i) < g(y^i)$ then, since for all $j$ we have $g(x^j) \leq g(y^j)$ (by \Cref{eq:dom1}) we get that $G(x) < G(y)$. Since $x \prec_R y$ we have some block $i$ such that $f(x^i) < f(y^i)$ or $g(x^i) < g(y^i)$, thus obtaining the desired result.

    Finally, \Cref{eq:dom2prime} follows directly from \Cref{eq:dom2}. It follows as $x \preceqF y$ implies $x \not\succ_F y$ which by \Cref{eq:dom2} implies $x \not\succ_R y$.
\end{proof}

The converse of~\eqref{eq:dom1} fails: for $\lotz$ with $m'=2$ and $n'=4$,
we have $F(1010\ 1101) \preceq F(1011\ 1100)$ but
$R(1010\ 1101) \not\preceq R(1011\ 1100)$
(in fitness values: $(1,2, 1) \preceq (1,2,2)$ but $(1,1,2,0) \not\preceq (1,0,2,2)$). The same example shows that the converse of
\Cref{eq:dom2} fails.

\begin{theorem}
    \label{thm:Pareto-optimal-solutions-of-RMO-and-GMO-are-the-same}
    Let~$B=(f,g)$ denote a bi-objective problem. Let $R = (2m')B$ and $F = (m'+1)B_{\text{FD}}$ be the repetitive and full-dimensional versions of $B$ on $m'$ blocks.
    Then a solution $x \in \{0,1\}^n$ is Pareto optimal w.r.t. $R$ if and only if $x$ is Pareto optimal w.r.t. $F$.
\end{theorem}
\begin{proof}
    Let us first assume $x$ is Pareto optimal w.r.t $R$. By contradiction, assume there exists some $y \succ_F x$ that strictly dominates $x$ w.r.t. $F$. Therefore, $f(x^i) \leq f(y^i)$ for all $i \in [m']$ and $G(x) \leq G(y)$, with at least one of the inequalities being strict.

    If for some block $j \in [m']$ we have $g(x^j) > g(y^j)$ then, since $G(x) \leq G(y)$, there is a $k \in [m']$ such that $g(x^k) < g(y^k)$. Since we also have $f(x^i) \leq f(y^i)$ for all $i \in [m']$, we get $x^k \prec_B y^k$. Since $x$ is Pareto optimal w.r.t. $R$,  by~\Cref{lem:repetitivePF}, $x^k$ is Pareto optimal w.r.t. $B$, a contradiction. In the other case, if for all blocks we have $g(x^i) \leq g(y^i)$ then immediately $y \succ_R x$, since either $f(x^j) < f(y^j)$ for some block $j$ or $G(x) < G(y)$. By assumption, however, $x$ is Pareto optimal w.r.t $R$. Both cases lead to a contradiction, therefore $x$ is Pareto optimal w.r.t. $F$.

    Second, let us assume $x$ is Pareto optimal w.r.t. $F$ and for contradiction assume there is some $y \succ_R x$. By \Cref{lem:general-domination-relation-between-GMO-RMO}, \Cref{eq:dom2}. if $y \succ_R x$ then $y \succ_F x$. However, by assumption $x$ is Pareto optimal, thus this leads to a contradiction. Therefore there is no $y$ such that $y \succ_R x$ and thus $x$ is Pareto optimal w.r.t. $R$.
\end{proof}

This theorem shows that from now we may speak of one notion of Pareto optimality w.r.t. both the repetitive and the full-dimensional versions. In the next corollary we show how the equality between Pareto optimality can be extended further, we include its proof in the Appendix.

\begin{corollary}
    \label{cor:identical-domination-for-Pareto-optimal-solutions-GMO-RMO}
    Let~$B=(f,g)$ denote some bi-objective problem. Let $R = (2m')B$ and $F = (m'+1)B_{\text{FD}}$ be the repetitive and full-dimensional versions of $B$ on $m'$ blocks. Consider two Pareto-optimal solutions~$x$ and $y$. Then $R(x) = R(y)$ if and only if $F(x) = F(y)$.
\end{corollary}

Notice that this implies there exists a bijection $h$ between the repetitive and full-dimensional Pareto fronts such that $x$ has value $r$ in $R$ if and only if it has value $h(r)$ in $F$. Semantically this means that two optimal solutions that are equally desirable in the repetitive variant are that as well in the full-dimensional variant. Technically this means that a set of Pareto optimal solutions cover the same parts of the Pareto front in both frameworks, so progress on the Pareto front is identical up to this representation bijection $h$. This similarity allows us to prove the following theorem.

\begin{theorem}
    \label{thm:coupling-on-Pareto-front}
    Let~$B = (f,g)$ be some bi-objective problem such that all solutions are Pareto optimal. Let $R = (2m')B$ and $F = (m'+1)B\fd$ be the repetitive and full-dimensional versions of $B$ on $m'$ blocks. Then for all rounds~$t$, the population of the \gsemo optimizing $R$ and $F$ denoted by~$P_t$~and $Q_t$, respectively, are identically distributed.
\end{theorem}
\begin{proof}
    We prove by induction on $t$ that, if both processes have the same population at time $t$, then their populations at $t+1$ are identically distributed.

    In the base case, the population of round 0 or 1 contains either no solution or one uniformly picked solution. In both processes this has the same distribution, so the claim hold trivially.

    Consider some round $t \geq 1$ with $P_t = Q_t$. In both processes, the \gsemo selects a parent uniformly at random and generates a child by standard bit mutation. Since these steps are only dependent on the current population, they are identical in distribution between $R$ and $F$. Therefore, we can couple the two processes so that in round $t+1$ they sample the same child $x \in \{0,1\}^n$.

    By \Cref{cor:identical-domination-for-Pareto-optimal-solutions-GMO-RMO}, $x$ has the same fitness value as some $y \in P_t =Q_t$ w.r.t. $R$ if and only if it does so w.r.t. $F$. Since every solution is Pareto optimal, a solution can only be discarded if it has the same fitness value as the new child. Therefore, the solutions removed by $x$ in $P_t$ are the same in $Q_t$. Thus, $P_{t+1}$ and~$Q_{t+1}$ are identically distributed.
\end{proof}

The following two sections are devoted to showing that the runtime result for several classic MOEAs on several classic benchmarks proven in~\cite{WiethegerD24} also hold for their full-dimensional variants. As in~\cite{WiethegerD24}, we first conduct these proofs for the GSEMO algorithm and then extend them to the other algorithms in Section~\ref{sec:extending-the-results-to-more-moeas}.


\section{Runtime Analysis for the \gsemo}
\label{sec:providing-the-same-upper-bounds-for-gsemo}

In this main technical section, we extend the known runtime guarantees for the \gsemo algorithm on the many-objective (repetitive) versions of the \omm, \lotz, and \ojzjk benchmarks from~\cite{WiethegerD24}  to the corresponding  full-dimensional version. By corresponding we mean that problem size $n$, block length $n'$, and number of blocks $m'=n/n'$ are equal, but the numbers $2m'$ and $m'+1$ of objectives are different. Our results will be natural in that corresponding benchmarks have equal Pareto fronts (see Theorem~\ref{thm:Pareto-optimal-solutions-of-RMO-and-GMO-are-the-same}), but non-trivial since the domination relations are different, leading to different population dynamics.
To profit from the existing proofs, we shall frequently employ stochastic domination and coupling arguments~\cite{Doerr19tcs}.

\bigbreak
\noindent
\textbf{\textsc{OneMinMax.}} To achieve identical results for the \omm benchmark, we argue a coupling between the repetitive and full-dimensional versions using \Cref{thm:coupling-on-Pareto-front}. Since the populations of the repetitive and full-dimensional problems will be identically distributed throughout the optimization process, also the runtime is the same.

\begin{theorem}[full-dimensional analogue of {\cite[ Theorem 1]{WiethegerD24}}]
    \label{thm:upper-bound-omm}
    Let $m = m'+1$. Consider the \gsemo optimizing~$m$\ommfd. Let~$E$ denote the number of function evaluations until the population covers the complete Pareto front, and let
    $$
        t := \left(\frac{\ln(2)m'+2}{\ln(n)} + 16\frac{{m'}^2+2m'}{n}+2\right)en\ln(n)S(\ommfd).
    $$
    Then $E \leq t+1$ with probability at least $(1-\frac1n)^2$ and $E[E] \leq (1-\frac1n)^{-2}t + 1$.
\end{theorem}

\bigbreak
\noindent
\textbf{\textsc{LeadingOnesTrailingZeros.}} For the \lotz benchmark, the second most popular benchmark in the theory of MOEAs, we show the following runtime guarantee.

\begin{theorem}[full-dimensional analogue of {\cite[ Theorem 5]{WiethegerD24}}]
    \label{thm:upper-bound-lotz}
    Let~$m=m'+1$. Consider the \gsemo optimizing~$m$\lotzfd. Let~$E$ denote the number of fitness evaluations until the population covers the complete Pareto front, and let
    \begin{equation*}
        t := \max\left\{1 , \frac{4m'^2\ln(n'+1) + 8m'\ln(n)}{n}\right\}4e\frac{n^2}{m'}S(\lotzfd)
    \end{equation*}
    Then~$E \leq t+1$ with probability at least~$(1 - \frac1n)^2$ and~$E[E] \leq (1-\frac1n)^{-2}t + 1$.
\end{theorem}

Since for the \lotz benchmark, not all solutions lie on the Pareto front, we cannot simply use \cref{thm:coupling-on-Pareto-front}. We also cannot directly follow the approach of \cite{WiethegerD24}, which was to track how a given target solution is reached via one-bit mutations. The reason is that such path-following arguments over both the leadingones and trailingzeros will not work as we may lose trailingzeros progress for our specific path. The solution is to consider a path over only the leadingones values to the all-ones string (\Cref{lem:lotz-hit}). Starting from this, we can use path-following arguments on the Pareto front to reach any other point (Lemma~\ref{lem:lotz-spread}). This is feasible as on the Pareto front we will not lose the progress. Due to this two-stage approach, our runtime guarantee is twice as large as the one shown in \cite{WiethegerD24}. We remark that usually guarantees in this field are stated only up to the asymptotic order of magnitude, so our bound matches that of \cite{WiethegerD24} in this sense.

\begin{lemma}
    \label{lem:lotz-hit}
    Let $m=m'+1$. Consider the \gsemo optimizing $m$\lotzfd. Let $T$ denote the number of iterations until the population contains $(1, \dots, 1)$, and let
    \begin{equation*}
        t_1 := \max\left\{1, 4\frac{\ln(nm')}{n'}\right\}2n'enS(\lotzfd).
    \end{equation*}
    Then $T \leq t_1$ with probability at least $1-\frac 1n$.
\end{lemma}

\begin{lemma}
    \label{lem:lotz-spread}
    Let $m=m'+1$. Consider the \gsemo optimizing $m$\lotzfd. Assume the population already contains the solution with only ones, $(1,\dots, 1)$. Let $T$ denote the number of iterations until the entire Pareto front is covered, and let
    \begin{equation*}
        t_2 := \max\left\{1, 4\frac{\ln(nm') + m'\ln(n'+1)}{n'}\right\}2en'nS(\lotzfd).
    \end{equation*}
    Then $T \leq t_2$ with probability at least $1-\frac 1n$.
\end{lemma}

\bigbreak
\noindent
\textbf{\textsc{OneJumpZeroJump.}} Our main result for the full-dimensional \ojzjk benchmark is as follows.

\begin{theorem}[full-dimensional analogue of {\cite[ Theorem 6]{WiethegerD24}}]
    \label{thm:jojz-upper-bound}
    Let~$m'\in \N_{\geq 2}$,~$n' \in \N_{\geq 4}$,~$m=m'+1$, and~$k \in [2..\frac{n'}2]$. Consider the \gsemo optimizing~$m$\ojzjkfd. Let~$E$ be the number of fitness evaluations until the population covers the complete Pareto front, and let
    \begin{equation*}
        t := (\ln(4)m'+\ln(n)+\ln(m'))\tfrac{13}3 en^k S(\ojzjkfd).
    \end{equation*}
    Then~$E \leq t+1$ with probability at least~$(1-\frac1n)^{5}$ and
    \begin{equation*}
        E[E] \leq (1-\tfrac1n)^{-2} (\ln(4)m'+2\ln(m'))\tfrac{13}3 en^k S(\ojzjkfd)+1.
    \end{equation*}
\end{theorem}

Our proof again reuses arguments from~\cite{WiethegerD24}. The proof given there consists of five steps. First, the authors consider the time to find any Pareto optimum, and then the time to obtain a solution with between $k$ and $n'-k$ ones, an ``inner optimum''. Both steps are done in Lemma~7 of~\cite{WiethegerD24}. Third, they consider the time until all corners of the inner part of the Pareto front are witnessed by the population. Then they analyze the time until all necessary ``jumps'' are made, that is all solution values corresponding to solutions with zero, $k$, $n'-k$, and $n'$ ones in each block are covered. Finally, they consider the time to cover the rest of the Pareto front.

Fortunately, in all but the first step only mutations from Pareto optima are regarded, and the time to select a particular parent is estimated by $1 / S(\ojzjk)$. These arguments we can reuse via a domination argument and Theorem~\ref{thm:coupling-on-Pareto-front}. Hence it is only the first step that requires some work, mostly again due to the different domination structure of the full-dimensional benchmark (Lemma~\ref{lem:hit-time-ojzj}).

We first prove a guarantee on the time until a Pareto optimal solution is sampled.

\begin{lemma}
    \label{lem:hit-time-ojzj}
    Let $m' \in \N$, $n' \in \N_{\geq 4}$, $n = n'm'$, $m = m'+1$, and $k \in [2..\frac{n'}2]$. Consider the \gsemo optimizing $m$\ojzjkfd. Let $T$ denote the number of iterations until the population contains a Pareto optimal solution and let
    \begin{equation*}
        t_1 := 2 \cdot \max\{2k, 8\ln(n)\}(n'-k)^{-1}enS(\ojzjkfd).
    \end{equation*}
    Then $T \leq t_1$ with probability at least $1-\frac 1n$.
\end{lemma}

For the remainder of the analysis of the runtime of the \gsemo on \ojzjk, we exploit the existing proof in \cite{WiethegerD24}. As the rest of the process only concerns Pareto optimal solutions, we consider a purely theoretical version of the \gsemo, \gsemon, which only works on the Pareto front. For this algorithm, the optimization processes for the full-dimensional and repetitive versions are the same and thus the analysis of \cite{WiethegerD24} carries over.


\section{Runtime Guarantees for Other MOEAs}
\label{sec:extending-the-results-to-more-moeas}
In this section, we extend the meta-theorem of~\cite{WiethegerD24} (Theorem 11) to the full-dimensional benchmarks. Consider an MOEA $\mathcal{A}$ that starts with $P_0\neq\emptyset$ and computes $P_t$ from $P_{t-1}$. Let $F=(m'+1)B\fd$, $R := (2m')B$, and assume there is $q\in\mathbb{Q}_{>0}$ such that, when $\mathcal{A}$ optimizes $F$:
\begin{enumerate}[topsep=2pt,itemsep=1pt,parsep=0pt]
    \item \emph{Monotonicity:} If in some iteration $t \in \mathbb{Z}_{\geq 0}$ a solution $x$ is generated, then for all $t'\geq t$ the population $P_{t'}$ contains some $x'$ with $x'\succeq_F x$.
    \item For every iteration $t \in \mathbb{Z}_{\geq 1}$ and every Hamming neighbor $x'$ of some $x\in P_{t-1}$, the probability to generate $x'$ in iteration $t$ is at least $q$. For \ojzj, the same holds for solutions at Hamming distance $k$ with probability $q_k$.
\end{enumerate}
Under (i) and (ii), the guarantee of~\cite{WiethegerD24} (Theorem 11) for $(2m')\lotz$ extends to $(m'+1)\lotzfd$ however with additional factor 2, as in \Cref{thm:upper-bound-lotz}. This follows as the proof of \Cref{thm:upper-bound-lotz} only uses (i) and (ii).

For $(m'+1)\ommfd$ and $(m'+1)\ojzjkfd$ we need two additional conditions.
\begin{enumerate}[topsep=2pt,itemsep=1pt,parsep=0pt]
        \item[(iii)] For each iteration~$t \in \Z_{\geq 1}$, parent selection and mutation are identically distributed for~\calA~ optimizing~$R$ or~$F$ given that the populations coincide at iteration~$t-1$.
        \item[(iv)] The distribution of the initial population is identical between~\calA~ optimizing either~$R$ or $F$.
\end{enumerate}
Under (i) to (iv), the guarantees of~\cite{WiethegerD24} (Theorem 11) for $(2m')\omm$ and $(2m')\ojzjk$ extend to $(m'+1)\ommfd$ and $(m'+1)\ojzjkfd$, respectively. This follows as for \Cref{thm:upper-bound-omm} we use a coupling argument between \omm and \ommfd, which only requires (iii) and (iv). For \ojzjkfd, \Cref{thm:jojz-upper-bound} uses (i) and (ii) for \Cref{lem:hit-time-ojzj} and (iii) and (iv) for the domination argument to conclude.

To conclude, to obtain the same runtime guarantees as in~\cite{WiethegerD24} for \ommfd and \ojzjkfd for a number of MOEAs we argue that conditions (iii) and (iv) are met by all MOEAs covered. Conditions (i) and (ii) are already argued by~\cite{WiethegerD24}.

For the \gsemo, it is the case; uniform selection and a uniform mutation are independent of the specific benchmark. Most MOEAs, (balanced) \NSGA; NSGA-III; SMS-EMOA; and $(\mu+1)$-SIBEA, all select a parent and sample a child in exactly the same way. Finally, SEMO and SPEA2 use a slightly different mechanism, the parent selection and mutation are still independent of the benchmark.

Thus we can extend the results obtained by~\cite{WiethegerD24} for these MOEAs from the repetitive variants of \omm, \lotz and \ojzjk to their full-dimensional versions (except the SEMO for \ojzjk).


\section{Size of the Largest Incomparable Sets}
\label{sec:speed-up-by-further-population-size-analysis}

The runtime bounds proven in \cite{WiethegerD24} for the repetitive benchmark were relatively tight for the \omm and \ojzjk benchmarks, namely linear in the size of the Pareto front and with a gap between upper and lower bound that is at most a small polynomial factor in~$n$. For the repetitive \lotz benchmark, the bounds deviated drastically, simply because the lower bound is linear in the size of the Pareto front and the upper bound linear in the size of the largest incomparable set. As shown in \cite{OprisDNS24}, these two quantities differ drastically for the repetitive \lotz benchmark, with the size of the Pareto front being $M(m\lotz) = {(n'+1)^{m'}}$ and the size of the largest incomparable set $S(m\lotz) = \Theta((n'+1)^{2m'-1})$.

While it is interesting to study problems in which these two quantities differ, this aspect implies for the moment that we do not understand very well the runtime of MOEAs on the $m\lotz$ benchmark. In this section, we show that the full-dimensional \lotz benchmark does not suffer from this difficulty -- both quantities agree. This implies that our upper bounds for the runtime on the $\lotzfd$ benchmark are as tight as the other bounds proven in this work.

\begin{theorem}
    \label{thm:MF-eq-SF}
    Let $B = (f,g)$ be a bi-objective problem and $m = m'+1$. Let $F = mB\fd$ denote the full-dimensional version of $B$ on $m'$ blocks. Then $M(B) = |f(\{0,1\}^{n'})| $ implies $ M(F) = S(F) = |f(\{0,1\}^{n'})|^{m'}$.

    In particular, we have $S(\lotzfd) = M(\lotzfd) = (n'+1)^{m'}$.
\end{theorem}

The proof builds on the following elementary lemma.

\begin{lemma}\label{lem:largest-incomparable-set-size}
     Let~$B=(f,g)$ be a bi-objective problem and $m = m'+1$, and let $F = mB\fd$ denote the full-dimensional version of $B$ on $m'$ blocks. Then $S(F) \leq |f(\{0,1\}^{n'})|^{m'}$.
\end{lemma}

\Cref{thm:upper-bound-lotz,thm:MF-eq-SF} now yield a tighter runtime guarantee for \lotzfd linear in $M(\lotzfd)$.


\section{Lower Bound for NSGA-II on \ommfd}
\label{sec:additional-results-for-nsga-ii}

Different from many other MOEAs, the NSGA-II has surprising difficulties when the number $m$ of objectives is more than two. This was proven in \cite{ZhengD24many} for the repetitive \omm benchmark (for even $m \ge 4$). Since at that time no $3$-objective \omm benchmark existed, the authors constructed one ad hoc, which turns out to be identical to the full-dimensional benchmark for $m=3$. For this, again an exponential lower bound was shown. We extend this lower bound result to the full-dimensional case for all $m \ge 3$.

\begin{theorem}
    \label{thm:nsgaii-lowerbound}
    Let $m=m'+1$, with $m'\geq 2$. Let $a > 1$ be a constant. Consider the \NSGA optimizing the $m\ommfd$ benchmark, using a population size of at most $N \leq aM(\ommfd)$. Then the time to fully cover the entire Pareto front is exponential in $n^{m-1}$ both in expectation and with high probability.
\end{theorem}

The reason for the difficulties of the NSGA-II is that the crowding distance for $m \ge 3$ does not well measure how isolated a point in the objective space is. This is visible from the following lemma, a main ingredient of our proof, which is a direct analogue of Lemma 1 in Section IV-C and Lemma 2 in Section V-B of~\cite{ZhengD24many}.

\begin{lemma}
    \label{lem:individual-positive-cdis}
    Let $m', n'\in \N_{\geq 2}$ and $m=m'+1$. Let $S$ be a set of individuals in $\{0,1\}^n$ that are pairwise non-dominated  with respect to the objective function $m$\ommfd. Then at most $4n +2m'+ 2$ individuals have a positive crowding distance.
\end{lemma}

The proof of Theorem~\ref{thm:nsgaii-lowerbound} follows the lines of the proofs in~\cite{ZhengD24many}. We can assume that the population size $N$ is at least $M(\ommfd)$ as otherwise there is nothing to show. By the above lemma, in each iteration the next population is selected mostly randomly: There is a small number $N_0 \le 4n + 2m' + 2$ of individuals with positive crowding distance, these are surely taken into the next population. The remaining $N-N_0 = \Theta(M(\ommfd))$ individuals to survive are selected randomly among the remaining $2N-N_0$ individuals in the combined parent-and-offspring population since all these individuals have the same crowding distance. With such a mostly random selection, with very high probability solution values are lost, and this is the reason for the exponential runtime.


\section{Conclusion}

In this work, we proposed the full-dimensional framework for extending bi-objective benchmarks to many-objective ones. In contrast to the repetitive framework, it yields an $(m-1)$-dimensional Pareto front with $m$ objectives, as in many practical problems, and allows odd numbers of objectives. We have shown that the runtime guarantees of \cite{WiethegerD24}, when expressed in terms of the size of the largest incomparable set, for many of the popular MOEAs on \oneminmax, \lotz and \ojzj carry over (possibly with constant-factor differences). For the full-dimensional \lotz, the largest incomparable set is as large as the Pareto front. This tightens the runtime guarantee from near-quadratic in the size of the Pareto front to linear. We further showed that the exponential lower bound of~\cite{ZhengD24many} for the NSGA-II on \oneminmax holds for the
full-dimensional version as well.

An obvious next step in this research would be to investigate whether the full-dimensional framework admits new techniques for proving tighter upper or lower runtime guarantees. It would also be interesting to see if the tighter guarantee for \lotz can be extended to the repetitive benchmark.

\begin{credits}
    \subsubsection{\ackname}
    Martin~S. Krejca is supported by the French National Agency for Research (ANR) via grant ANR-25-CE23-2418-01. This work is also supported by the FMJH Program Gaspard Monge for optimization and operations research and their interactions with data science.
\end{credits}



\bibliographystyle{splncs04}
\bibliography{alles_ea_master,ich_master}

\newpage
\appendix
\section{Appendix}
\label{sec:appendix}

\subsection{Preliminaries}
In this appendix, we include the pseudo-code for the \gsemo algorithm.

\begin{algorithm}[H]
    \caption{The \gsemo maximizing a multi-objective problem $f:\{0,1\}^n \to \R^m$.}
    Sample $x \in \{0,1\}^n$ uniformly\;
    $P_0 := \{x\}$\\
    \For{$t=1,2, ...$}{
        Select $x \in P_{t-1}$ uniformly at random\\
        Create $y$ by flipping each bit of $x$ with probability $\frac{1}{n}$\\
        \If{no solution in $P_{t-1}$ strictly dominates $y$}{
            $P_t := (P_{t-1} \setminus \{z \in P_{t-1} \mid z \preceq y\}) \cup \{y\}$\;
        }
    }
\end{algorithm}

\subsection{Proofs}
This appendix, to be consulted by the reviewers at their discretion, contains the formal mathematical proofs of the result of this work. They are given here so that the reviewers can confirm the correctness of our results. They are not necessary to understand the paper itself.

\begin{proof}[of \Cref{lem:repetitivePF}]
    First, suppose $x$ is Pareto optimal w.r.t. $R$, and by contradiction assume there is some solution $y \in \{0,1\}^{n'}$ such that $x^j \prec_B y$, for a block $j \in [m']$. Let $z := x^1 \dots x^{j-1} y x^{j+1} \dots x^{m'}$. Clearly $f(z^i) \geq f(x^i)$ and $g(z^i) \geq g(x^i)$ for all $i \neq j$. Since $z^j = y \succ_B x^j$, we have $f(z^j) \geq f(x^j)$ and $g(z^j) \geq g(x^j)$, with one inequality strict. Therefore, $z \succ_R x$, which is a contradiction as $x$ is Pareto optimal w.r.t. $R$. Thus, there can be no solution that strictly dominates $x^i$ w.r.t. $B$ for all blocks $i \in [m']$, so $x^i$ is Pareto optimal w.r.t $B$.

    Second, suppose $x^i$ is Pareto optimal w.r.t. $B$ for all blocks $i \in [m']$, and by contradiction assume there is a solution $y \succ_R x$. Then there exists some $j \in [m']$ such that $f(x^j) \leq f(y^j)$ and $g(x^j) \leq g(y^j)$, with one inequality strict. This implies $x^j \prec_B y^j$, which is a contradiction. Therefore, no solution strictly dominates $x$ w.r.t. $R$, that is, $x$ is Pareto optimal w.r.t $R$.
\end{proof}

\begin{proof}[of \Cref{cor:identical-domination-for-Pareto-optimal-solutions-GMO-RMO}]
    If $R(y) = R(x)$, then immediately we have $F(x) = F(y)$ by construction of the full-dimensional benchmark.

    Assume $F(x) = F(y)$. By definition we have $f(x^i) = f(y^i)$ for all blocks $i\in[m']$. By contradiction assume for some $j \in [m']$ we have $g(x^j) \neq g(y^j)$, w.l.o.g. $g(x^j) < g(y^j)$. This implies that $x^j \prec_B y^j$. However, since $x$ is Pareto optimal w.r.t. $R$, by \Cref{lem:repetitivePF}, $x^j$ is Pareto optimal w.r.t. $B$. This leads to a contradiction, therefore $g(x^i) = g(y^i)$ for all blocks $i \in [m']$, so $R(x) = R(y)$.
\end{proof}

\begin{proof}[of Theorem~\ref{thm:upper-bound-omm}]
    By~\Cref{thm:coupling-on-Pareto-front}, the populations of the full-dimensional  and repetitive versions --- here \ommfd and \omm --- are identically distributed at every round.
    \Cref{cor:identical-domination-for-Pareto-optimal-solutions-GMO-RMO} implies that if the two populations~$P_t$ and~$Q_t$ are the same, they cover the same portion of the Pareto front (up to a bijection).
    Therefore, since the populations are identically distributed, the time to cover the Pareto front is also identically distributed.
\end{proof}

\begin{proof}[of Lemma~\ref{lem:lotz-hit}]
    We mark a solution $c$ of the population, initially the starting solution, and consider the time it takes for the marked solution to become $(1,\dots,1)$. Whenever a solution $c'$ is added to the population such that $\text{LO}(c^i) \leq \text{LO}(c'^i)$ for all blocks $i$, the solution $c'$ becomes the new marked solution. Denote by $c_t$ the marked solution after iteration $t$. Note that the number of leading ones in a block is a monotone property under domination in the \gsemo. Consequently, the number of leading ones of the marked solution never decreases in any block.

    Let $d_i := n' - \text{LO}(x_0^i)$ denote the distance of block $i$ of the starting solution $x_0$ to $(1,\dots,1)$, and let $T_i$ denote the number of iterations until the $i$-th block of the marked solution consists of only ones. In each iteration, the probability of selecting $c$ as the parent, flipping exactly the zero bit directly after the leading ones of block $i$, and leaving all other bits unchanged is at least $q := \frac{1}{enS(\lotzfd)}$. Therefore, in each iteration, the marked solution makes progress in block $i$ with probability at least $q$.

    Let $t_1'= \lfloor t_1 \rfloor$. For $j \in [t_1']$, let $X_j \sim \text{Bern}(q)$, and let $X = \sum_{j=1}^{t_1'} X_j$.
    Then $\min\{X, n' - \text{LO}(x_0^i)\}$ is stochastically dominated by the true progress $\text{LO}(c_{t_1'}^i) - \text{LO}(x_0^i)$ in block~$i$.
    Thus, $\Pr[T_i > t_1']  = \Pr[\text{LO}(c_{t_1'}^i) - \text{LO}(x_0^i) \leq d_i-1] \leq \Pr[X \leq d_i -1]\leq \Pr[X \leq n'-1]$. Since $t_1 \geq 2n'q^{-1}$, we have $E[X] = q t_1' > 2n'-1$. This gives
    \begin{equation*}
        \Pr[X \leq n'-1] \leq \Pr[X \leq n'- \tfrac 12] \leq \Pr[X \leq \tfrac12 E[X]].
    \end{equation*}
    A multiplicative Chernoff bound yields
    \begin{equation*}
        \Pr[T_i > t_1'] \leq \Pr[X \leq \tfrac12 E[X]] \leq \exp(-\tfrac18E[X]) \leq \exp(-\tfrac18 q t_1').
    \end{equation*}
    Since $q t_1' \geq 8\ln(nm')$, we obtain $\Pr[T_i > t_1'] \leq \frac1{nm'}$. A union bound over all $m'$ blocks shows that, with probability at least $1-\frac1n$, the solution $(1,\dots,1)$ is in the population after $t_1'$ iterations.
\end{proof}

\begin{proof}[of Lemma~\ref{lem:lotz-spread}]
    Consider some Pareto-optimal solution value $v := (a_1, a_2, \dots , a_{m'})$, where we leave out $G(\cdot)$ for ease of notation. We again mark a solution $c$ of the population, initially $c := (1,\dots, 1)$, and we denote $d^i(c) := \text{LO}(c^i) - a_i$. Whenever a new Pareto-optimal solution $c'$ is sampled such that $d^i(c) > d^i(c') \geq 0$ for some block $i$ and $d^j(c) \geq d^j(c') \geq 0$ for all blocks $j \neq i$, then $c'$ replaces $c$ as the marked solution. Denote by $c_t$ the marked solution after iteration $t$. We require $d^i(c')$ to be non-negative so that we never overshoot the target. So, we replace the marked solution whenever it moves closer to the target in some block, without overshooting the target in that block and without worsening any other block.

    As in \Cref{lem:lotz-hit}, with probability at least $q := \frac{1}{enS(\lotzfd)}$ we select the marked solution as the parent, flip one specific bit, and keep all other bits unchanged. Here, the flipped bit is the last leading one of a block $i$ with $d^i(c) > 0$. This decreases $d^i(c)$ by exactly one and leaves all other blocks unchanged, so we do not overshoot.

   Let $t_2'= \lfloor t_2 \rfloor$ and let $T_i$ denote the time until the $i$-th block has $a_i$ leading ones, for $i \in [m']$. For $j \in [ t_2' ]$, let $X_j \sim \text{Bern}(q)$ , and let $X = \sum_{j=1}^{ t_2'} X_j$. Then $\min\{X, n'- a_i\}$ is stochastically dominated by the true progress $n'- \text{LO}(c_{t_2'}^i)$ in block $i$. Thus, $\Pr[T_i > t'_2] = \Pr[n'- \text{LO}(c_{t_2'}^i) \leq n'- a_i-1] \leq \Pr[X \leq n' -a_i -1] \leq \Pr[X \leq n'-1]$. Since $t'_2 \geq 2n'q^{-1}$, we have $E[X] = qt'_2 > 2n'-1$. As in the previous lemma, this gives
    \begin{equation*}
        \Pr[X \leq n'-1] \leq \Pr[X \leq \tfrac12 E[X]] \leq \exp(-\tfrac 18 E[X]).
    \end{equation*}

    Since also $t'_2 \geq 8(\ln(nm') + m'\ln(n'+1) )q^{-1}$, we have $E[X] = qt'_2 > 8(\ln(nm') + m'\ln(n'+1))$. This gives $\Pr[X \leq n'-1] \leq \frac1{nm'(n'+1)^{m'}}$. A union bound over all $m'$ blocks shows that, with probability at least $1 - \frac 1 {n(n'+1)^{m'}}$, a solution with target value $v$ is reached. A final union bound over the $(n'+1)^{m'}$ values on the Pareto front shows that, with probability at least $1-\frac 1n$, we have sampled all solutions on the Pareto front.
\end{proof}

\begin{proof}[of \Cref{thm:upper-bound-lotz}]
    From~\Cref{lem:lotz-hit,lem:lotz-spread} and $t \geq 2t_2 \geq t_1 + t_2$, we obtain that with probability at least $(1 - \frac1n)^2$, the \gsemo covers the entire Pareto front in $t$ iterations.

    We obtain the expected value of $E$ by a restart argument. Since in $\lfloor t \rfloor$ iterations the probability of not having found the full Pareto front is at most $\frac1n$, we can retry with another set of $t$ iterations until we have found the Pareto front. This estimates the expected runtime as
    \begin{equation*}
        E[E] \leq 1 + \sum_{i=0}^{\infty} (\tfrac1n)^i \lfloor t \rfloor \leq (1-\tfrac 1n)^{-2}t +1.
    \end{equation*}
\end{proof}

\begin{proof}[of \Cref{lem:hit-time-ojzj}]
    Consider some initial solution $x_0$. We mark a solution $c$, initially $c = x_0$. Whenever a new solution $c'$ is sampled and accepted into the population such that $\text{OJ}(c'^i) \geq \text{OJ}(c^i)$ for all blocks $i \in [m']$, we mark $c'$ as the new marked solution.

    For a block $i$, we define
    \begin{equation*}
        d^i(x) = \max\{0, 2k - \text{OJ}(x^i)\}.
    \end{equation*}
    By our rule for marking solutions it follows directly that $d^i(c)$ is non-increasing. Moreover, $d^i(x) =0$ if and only if $|x^i|_1 \in [k, n'-k] \cup \{n'\}$, which implies $x^i$ is Pareto optimal w.r.t. $2\ojzjk$. Note that even though $x^i = 0\dots0 $ is Pareto optimal we have $d^i(x) > 0$. This is needed to have $d^i$ non-increasing.

    As long as $d^i(c) > 0$, the probability that $d^i(c)$ decreases by at least one in an iteration is at least $p := (n'-k)q$, where $q := \frac1{enS(\ojzjkfd)}$. This follows as, if $d^i(c) > 0$, then $|c^i|_1 \in [0..k-1]$ or $|c^i|_1 \in [n'-k+1..n'-1]$. In the first case, at least $n'-k+1$ bits of block $i$ are zero, and in the second case at least $n'-k +1$ bits of block $i$ are one. Flipping exactly one of these bits (and leaving all other bits unchanged) increases $\text{OJ}(c^i)$ by at least one and therefore $d^i(c)$ decreases by at least one. This happens with probability at least $(n'-k)q$ (we use the weaker bound $n'-k$ for aesthetic reasons).

    It remains to argue that such a child $c'$ is accepted into the population. This follows as for $c'$ we have $\text{OJ}(c^j) \leq \text{OJ}(c'^j)$ for all blocks $j \in [m']$ and $d^i(c) > d^i(c')$ for block $i$ where we flip a bit. By contradiction assume there exists some $y$ in the population such that $y \succ c'$. Then $\text{OJ}(y^j) \geq \text{OJ}(c'^j) \geq \text{OJ}(c^j)$ and since $d^i(c) > d^i(c')$, we must also have $\text{OJ}(y^i) \geq \text{OJ}(c'^i) > \text{OJ}(c^i)$. Therefore, whenever $y$ or $c$ was added to the population, $y$ should have become or stayed the marked solution, not $c$, which is a contradiction.

    Let $t'_1 = \lfloor t_1 \rfloor$ and let $T_i$ denote the number of iterations until block $i$ is Pareto optimal w.r.t. $2\ojzjk$. Then $\Pr[T_i > t'_1] \leq \Pr[d^i(c_t) > 0]$. Let $X_j \sim \text{Bern}(p)$ be independent and let $X = \sum_{j=1}^{t_1'} X_j$. Then the true progress $d^i(x_0) - d^i(c_{t'_1})$ dominates $\min\{X, d^i(x_0)\}$. Hence $\Pr[d^i(c_{t'_1}) > 0] \leq \Pr[X \leq d^i(x_0)-1] \leq \Pr[X \leq 2k - 2]$. Since $E[X] = t'_1p \geq 4k-1$ we have
    \begin{equation*}
        \Pr[X \leq 2k - 2] \leq \Pr[X \leq \tfrac12 E[X]]
    \end{equation*}
    Since $E[X] = t'_1 p \geq 8\ln(nm')$, a Chernoff bound gives
    \begin{equation*}
        \Pr[X \leq 2k-2] \leq \exp(-\tfrac 18 E[X]) \leq \frac 1{nm'}
    \end{equation*}

    A union bound over all $m'$ blocks shows that, with probability at least $1 - \frac1n$, we have $d^i(c) = 0$ for all blocks $i$, and hence the marked solution is Pareto optimal.
\end{proof}

\begin{proof}[of \Cref{thm:jojz-upper-bound}]
To reuse most of the analysis for the repetitive \ojzjk problem from~\cite{WiethegerD24}, we regard the following artificial \gsemon algorithm (here defined for a general setting).

Consider a given problem $f$ together with a number $S$ that is at least as large as $S(f)$ and a set of solutions $P_0$ that contains at least one solution that lies on the Pareto front of $f$. For this, the \gsemon works as follows. The population is initialized with $P_0$. In each iteration, the algorithm samples a parent individual uniformly from the population $P$ with probability $|P|/S$, otherwise it samples no parent. Consequently, each member of the population has a probability of $1/S$ to be chosen (mutually exclusively). If a parent is chosen, then an offspring is generated as in the \gsemo, however, this may enter the population (according to the usual rules) only if it is Pareto optimal. If no parent is chosen, nothing happens in this iteration (but we count this nevertheless as one iteration and one function evaluation).

A simple coupling argument shows that at any time, the population of this algorithm is a subset of the population of the \gsemo initialized with $P_0$. Consequently, on any problem the runtime of the \gsemon is an upper bound for the one of the \gsemo (with same initialization).

We note that Theorem~\ref{thm:coupling-on-Pareto-front} immediately extends to the \gsemon. From this, we obtain that the runtime of the \gsemon, initialized with a particular initial population $P_0$ containing at least one Pareto optimum, is the same on the repetitive and the full-dimensional version of \ojzjk.

  We estimate the runtime of the \gsemo on \ojzjkfd as follows.  By \Cref{lem:hit-time-ojzj}, the time until a Pareto optimal solution is sampled is at most $t_1$ with probability at least $1 - \frac1n$. From this moment on, the remaining runtime is stochastically dominated by the runtime of the \gsemon with $S = S(\ojzjkfd)$, initialized with the current population. That runtime is equal to the runtime of the same \gsemon on $(2m')\ojzjk$, where we exchange $S(\ojzjk)$ for $S(\ojzjkfd)$. This exchange is allowed because the analysis in \cite{WiethegerD24} uses $S(\ojzjk)$ only as a parameter such that each member of the population is selected as parent with probability at least $1/S(\ojzjk)$. For $\ojzjkfd$ this is satisfied by $S(\ojzjkfd)$. By \cite{WiethegerD24}, the latter with probability at least $(1-\frac 1n)^4$  is at most
    \begin{align*}
        t_2 := & \max\{2m', 8\ln(n)\}\binom{\frac n {m'}}{k}^{-1}\frac1{q_k} & \text{(\cite{WiethegerD24} Lemma 7)}  \\
               & + \left(\ln(2)\frac{m'}{\ln(n)} + 2\right)\frac1q \ln\left(\frac n{m'} -2k\right) & \text{(\cite{WiethegerD24} Lemma 8)}  \\
               & + \left(\frac{\ln(4)m'+ \ln(n)}{\ln(m')}+1\right)\frac1{q_k}\ln(m')    & \text{(\cite{WiethegerD24} Lemma 9)}  \\
               & +\max\left\{8\left(\ln(nm')+m'\ln\left(\frac n{m'} - 2k+3\right)\right)\right.,                                                        \\
               & \hspace{1.4cm} \left. 2\left(\frac n {2m'}-k\right)\right\}\frac{2m'}{qn},                       & \text{(\cite{WiethegerD24} Lemma 10)}
    \end{align*}
    where $q_k = \frac 1 {en^k S(\cdot)}$.

    In summary, we have $E \leq t_1 + t_2 + 1$ with probability at least $(1 - \frac 1n)^5$. The bound on the expectation follows again from a restart argument.
\end{proof}

\begin{proof}[of \Cref{lem:largest-incomparable-set-size}]
    Let $P$ be a set of solutions. If $P$  contains two solutions $x$ and $y$ with $f(x^i) = f(y^i)$ for all $i \in [m']$, then these two solutions are not incomparable. Consequently, an incomparable set $P$ satisfies $|P|
    = |\{(f(x^1), \dots, f(x^{m'})) \mid x \in P\}| \le |\{(f(x^1), \dots, f(x^{m'})) \mid x \in \{0,1\}^n\}|
    \le |f(\{0,1\}^{n'})|^{m'}$.
\end{proof}

\begin{proof}[of \Cref{thm:MF-eq-SF}]
    Consider some vector $(a_1, \dots, a_{m'})$ with $a_i \in  f(\{0,1\}^{n'})$ for all $i \in [m']$. Since $M(B) = |f(\{0,1\}^{n'})|$ for each $a_i$ there exists a Pareto optimal solution $x^i$ such that $f(x^i) = a_i$. Thus, by \Cref{lem:repetitivePF,thm:Pareto-optimal-solutions-of-RMO-and-GMO-are-the-same}, $x := x^1x^2\dots x^{m'}$ is Pareto optimal w.r.t. $F$. Thus $M(F) \geq M(B)^{m'}$. Since by construction $M(F) \leq S(F)$ and by \Cref{lem:largest-incomparable-set-size} $S(F) \leq |f(\{0,1\}^{n'})|^{m'}$ we get:
    \begin{equation*}
        |f(\{0,1\}^{n'})|^{m'} \leq M(F) \leq S(F) \leq |f(\{0,1\}^{n'})|^{m'}
    \end{equation*}

    We now conclude by noticing that $M(\lotz) = n'+1 = |\text{LO}(\{0,1\}^{n'})|$.
\end{proof}

\noindent
\emph{Proof-Sketch of \Cref{lem:individual-positive-cdis}.} The proof follows from the remark after Lemma~1 in Section IV-C of~\cite{ZhengD24many} that gives a general bound on the number of individuals with positive crowding distance of $2\sum_{i=1}^{m}\nu_i$, where $\nu_i$ is the number of values objective $i$ can attain. Notice that each $f$-objective (each $f_i$) can attain $n'+1$ values, and the $G$ objective can attain $n+1$ values.

\bigbreak
\noindent
\emph{Proof-Sketch of \Cref{thm:nsgaii-lowerbound}.} The basic idea of the proof is to show that in many rounds, the number of solutions with crowding distance zero is very large, forcing the algorithm to make arbitrary decisions on the removal of solutions.

Consider iteration $t$ and let $R_t$ denote the combined population of parents and children. Let $M'$ denote the size of the part of the Pareto front that is covered by $R_t$. For some constant $\gamma \in [4/5,1)$, two cases are considered. First, if $M' < \gamma M(\ommfd)$ then the next generation will also have at most $\gamma M(\ommfd)$ with probability one, as the survival criteria only remove solutions. This is not the interesting case, and it might be the case that the first $\gamma$ part of the Pareto front is covered quickly.

Second, consider the case $M' \geq \gamma M(\ommfd)$. Let $A$ denote the number of individuals with positive crowding distance and $N$ denote the bound on the population size. It can be shown that $N \geq A$, which implies that in $R_t$ there are $2N - A \geq N$ solutions with crowding distance zero. This means that the $N$ solutions that must be removed from $R_t$ to yield the next generation can only be chosen arbitrarily from among the $2N - A$ solutions with zero crowding distance.

It is shown that doing this removal process yields, with probability at least $1 - \exp(-\Omega(M))$, that at least $\frac18 \gamma M(\ommfd)$ objective values of the Pareto front are not covered after the survival selection. Therefore, covering the final part of the Pareto front takes at least exponential time.

To extend this argument to the full-dimensional case we must show that $N \geq A$ still holds in the second case. First, $A \leq 4n + 2m' + 2$, the number of solutions with positive crowding distance in some iteration. Then for some constant $\gamma \in [4/5,1)$, let $N \geq (\gamma/2)M(\ommfd)$ by assumption (the other case is covered separately in the proof of Theorem 1, Section IV-B). Since
\begin{align*}
    N & \geq \frac{\gamma}2(n'+1)^{m'} \geq \frac25(n'+1)^{m'/2}(n'+1)^{m'/2} \\& \geq \frac 25 (1+n/2)(1+n/2)
    =\frac25(1+n+n^2/4)
\end{align*}

For $n \geq 5m' + 5$ and $n \geq 40$ we have $N \geq A$.

}

\end{document}